\documentclass[11pt]{article}

\usepackage[margin=1in]{geometry}

\usepackage{microtype}
\usepackage{amsmath,amssymb,mathtools}
\usepackage{graphicx,booktabs}
\usepackage{parskip}
\usepackage[round,semicolon]{natbib}
\usepackage[colorlinks=true,citecolor=blue,linkcolor=blue,urlcolor=blue]{hyperref}
\usepackage[nameinlink,capitalize]{cleveref}
\usepackage[table]{xcolor}

\usepackage{tikz}
\usetikzlibrary{fit, positioning, backgrounds, calc}

\author{\small Marc Neumann}

\begin{document}

\title{Shorter Sequences, Faster Models: Sequence Length Compression as a Stackable Primitive for LLM Training and Inference}

\date{}

\maketitle

\begin{abstract}
The efficiency of decoder-only LLMs is routinely improved by making attention cheaper per token: reducing KV-cache size, restricting the receptive field, or replacing the attention operator. All of these leave the number of tokens flowing through the network unchanged, so the FFNs and the token-wise projections continue to scale with full sequence length, and in most cases the attention cost does as well. Existing approaches that do shorten the sequence pay for it elsewhere, through restructured generation, separate decoders, or compression applied post hoc to a frozen model. We show that neither is necessary: a single normalization-projection module between the embedding layer and an otherwise unchanged transformer trunk suffices to pretrain a decoder-only LLM that operates natively on a compressed sequence, including the tokens it generates. A training construction that covers every autoregressive decoding state exactly once eliminates train-inference mismatch and requires no hyperparameters beyond the compression factor $X$. In controlled experiments at 79M--537M scale, with throughput measured up to 7B parameters, quality approaches parity with the uncompressed baseline as models grow (near parity at $2\times$ compression and 537M parameters), while sequence length compression accelerates prefill, decode, and training simultaneously, and stacks multiplicatively with GQA, with prefill speedups approaching $X^2$ at 1M context, all without requiring new inference kernels. Sequence length is therefore a trainable property of the model: compressing it shortens every part of the network and composes with existing efficiency methods.
\end{abstract}

\section{Introduction}
Training and inference efficiency is one of the defining frontiers for Large Language Models (LLMs), and the pressure increasingly comes from context length rather than parameter count alone: long contexts are becoming the norm rather than the exception. Full softmax attention remains the gold standard for language modeling quality, but the compute needed scales quadratically with sequence length $T$, making prefill a primary bottleneck, while the feed-forward networks (FFNs), the token-wise projections, and the KV cache all scale at least linearly with $T$.

Currently deployed architectural responses to this pressure primarily modify the attention mechanism itself, along three axes: they reduce the needed KV cache size, restrict which positions may interact, or replace the attention operator.

KV-cache methods such as grouped-query attention (GQA) \citep{ainslie2023gqa} and multi-head latent attention (MLA) \citep{deepseekv2} increase decode throughput by reducing memory pressure due to reduced KV-cache size, but they leave prefill attention compute almost untouched. Receptive-field methods such as sliding-window attention \citep{beltagy2020longformer,jiang2023mistral} and indexer-based token selection \citep{yuan2025nsa,deepseekv32} limit which tokens may interact, cutting compute at the cost of guaranteed global context retrieval. Operator-replacement methods replace softmax attention altogether: linear attention \citep{katharopoulos2020linear} and state-space models such as Mamba \citep{gu2023mamba} reduce complexity to $\mathcal{O}(T)$, but pay with a limited state size.

While some of these approaches reduce prefill and training FLOPs, none of them reduces the number of tokens flowing through the network: the FFN and every token-wise projection still process all $T$ positions, so the linear cost terms continue to scale with $T$. Additionally, several of the more aggressive variants rely on specialized inference kernels or are available only in recent, model-specific serving stacks, which complicates deployment in standard frameworks. Orthogonal systems-level techniques such as mixture-of-experts feed-forward layers, quantization, and speculative decoding reduce per-token compute, memory footprint, or the number of decoding steps, but likewise leave the token count fixed.

Reducing the sequence itself is the one lever that reduces FLOPs in all parts of the model at once, including the FFNs and projections. Prior token-reduction approaches, however, pay the full-resolution cost somewhere else: soft-context methods compress a model's input through a separate encoder pass that still reads every token \citep{ge2023icae,mu2023gist,refrag2025}; hierarchical and block-level architectures shorten the computation but restructure generation around local decoders, upsampling paths, or learned patch boundaries \citep{yu2023megabyte,ho2024block,hnet2025}; and input-level merging methods compress the input of an existing model while generation proceeds at full token resolution \citep{xu2026ktm,lan2026umim}.

To our knowledge, no existing method pretrains a decoder-only LLM that operates natively on a compressed sequence, including the tokens it generates, within an otherwise unchanged architecture. In this paper, we close this gap with a minimal design and assess it with a controlled scaling study of models with 79M, 234M, and 537M non-embedding parameters, together with throughput benchmarks on real hardware in vLLM, including a 7B-scale validation with randomly initialized weights to isolate purely architectural gains. Quality is compared against a standard MHA baseline, GQA variants, and the identical architecture without compression (the MHA $1\times$ control), which separates the overhead of the added components from the effect of compression itself.

Our contributions are threefold:

\begin{enumerate}

\item A lightweight, stackable sequence length compression module for decoder-only LLMs: a single normalization-projection block at the model input that shrinks the sequence by a factor $X$ while preserving exact attention mechanics over the compressed sequence, requiring no custom inference kernels and no architectural changes beyond the input layer.

\item A controlled quality analysis showing that the degradation caused by compression shrinks as models grow, across all tested compression ratios: at 537M parameters, $2\times$ compression reaches near parity with the MHA $1\times$ control, and RULER NIAH confirms that individual tokens remain retrievable from the compressed context across the full trained range up to 8192 tokens (\cref{app:niah_subtasks}).

\item Empirical evidence that the method delivers consistent prefill throughput gains in vLLM up to 7B parameters at decode throughput parity with cache-matched GQA, including stacked GQA configurations at combined KV-cache reductions of $4\times$ and $8\times$.

\end{enumerate}

These results establish sequence length compression as a viable, low-overhead complement to existing efficiency optimizations: rather than changing how attention is computed, it changes how much sequence there is to attend over.

\section{Related Work}
\label{sec:related_work}

Existing efficiency work leaves the number of positions flowing through the network unchanged: KV-cache methods such as GQA \citep{ainslie2023gqa} and MLA \citep{deepseekv2}, receptive-field restriction \citep{beltagy2020longformer,yuan2025nsa,deepseekv32}, attention-operator replacement \citep{katharopoulos2020linear,gu2023mamba}, and systems-level levers such as mixture-of-experts feed-forward layers \citep{fedus2022switch}, quantization \citep{liu2024kivi}, and speculative decoding \citep{leviathan2023speculative} all operate on the sequence the model is given or reduce its per-token cost. Because our module changes only the length of the sequence entering an otherwise unchanged trunk, these methods remain architecturally compatible with ours, and their savings compose with ours.

Among attention-level methods, the closest to ours in terms of the cost surface it attacks is Compressed Convolutional Attention \citep{figliolia2025cca}: trained natively, it computes attention inside a low-dimensional latent space and thereby reduces attention FLOPs, KV-cache size, and projection parameters simultaneously, at the cost of additional convolutional components after the query and key projections. It reduces the cost per position, however, not the number of positions: the FFN and the token-wise projections still process all $T$ tokens, and decoding remains at full resolution. 

Reducing the token count itself goes one step further: attention can remain exact and stock kernels suffice while the sequence the model processes shrinks. Prior work along this line falls into three groups, depending on where the full-resolution computation is paid.

\textbf{Hierarchical architectures} \
Hierarchical language models shorten parts of the stack: Funnel-Transformer pools and re-expands across depth, motivated by the prior that nearby tokens can be gradually merged into larger semantic components \citep{dai2020funnel}, and Hourglass applies the same shortening in decoder-only models with a reshape-and-project operator, returning to full resolution for the output \citep{nawrot2021hourglass}. Dynamic Token Pooling uses learned block boundaries to adaptively pool within a hierarchical model \citep{nawrot2022pooling}.

Block-level architectures restructure generation around coarse units: a global transformer runs over patches, and Megabyte, Block Transformer, and the Byte Latent Transformer delegate within-patch generation to a separate local decoder \citep{yu2023megabyte,ho2024block,blt2024}, while related designs route selected tokens through the trunk or interleave patch levels inside a single backbone \citep{synergy2025,hnet2025}. Block Transformer, the closest hierarchical design to ours, compresses each block of tokens into a single embedding by concatenation and generates within blocks with a separate local token decoder \citep{ho2024block}.

These designs reduce where the expensive computation runs, but they change the architecture: generation is restructured around local decoders or upsampling paths, and full-resolution processing happens somewhere in the system. None of them keep an unchanged trunk over a compressed sequence.

\textbf{Soft-context compression} \
A second group keeps the decoder untouched and compresses its input. Gist tokens \citep{mu2023gist} and in-context autoencoders \citep{ge2023icae} let a LoRA-adapted model rewrite a context as a handful of soft tokens, AutoCompressor accumulates summary vectors across segments \citep{chevalier2023autocompressor}, and a family of compressors passes shorter soft prefixes to a frozen or adapted decoder \citep{refrag2025,simplecontext2025}, with ICFormer making the compression pass itself cheap through cross-attention over learnable digest tokens \citep{icformer2025}. Discrete prompt pruning such as LLMLingua \citep{jiang2023llmlingua,pan2024llmlingua2} removes low-information tokens from prompts offline through a separate scorer model. Post-hoc pruning inside the trunk, by contrast, shortens what a pretrained checkpoint computes: tokens are progressively dropped across layers and re-selected at every generation step \citep{lazyllm2024}, or fixed once per prompt before decoding begins \citep{jo2025fastkv}.

In all of these, the model is pretrained at full resolution and compression is applied to it rather than native to it: the full-resolution cost is paid somewhere else, by the scorer that reads every token or by the lower layers that still see all of them, rather than avoided.

\textbf{Input-level embedding merging} \
Closest to our design are methods that map raw token embeddings, before any contextual computation, onto a shorter sequence.

In language modeling, K-Token Merging (KTM) \citep{xu2026ktm} motivates input merging through redundancy in the embedding space: it merges each contiguous group of $K$ token embeddings into one input embedding via mean pooling plus a zero-initialized learned residual, and trains this compressor jointly with a LoRA adaptation of a frozen decoder. However, compression applies to the prompt only: generated tokens are appended uncompressed, and the training loss is restricted to these uncompressed positions, so compressed embeddings are learned exclusively as context to condition on, never as positions that themselves carry prediction targets. KTM itself lists extending compression to generated tokens as its first direction for future work.

UMIM \citep{lan2026umim} selects mergeable spans by n-gram frequency in a general text corpus and collapses each into a surrogate embedding produced by a small attention-based merge module, trained to match the output distribution of a frozen base model.

Patch-Level Training \citep{shao2024patch} aggregates fixed groups of tokens into patches as a bootstrapping stage for standard token-level models.

These methods establish that input-level grouping is viable, and KTM shares our placement, our fixed contiguous grouping, and a similarly lightweight compressor.

\textbf{Positioning} \
Existing methods treat sequence-length reduction as a post-hoc efficiency technique or as a restructured architecture, rather than as a native operating mode of an otherwise unchanged model. Our design is placed at the input, applied to decoded output as well, with no modification to the model trunk, no recovery mechanism, no second decoder, and no return to full resolution.

\section{Method}

\begin{figure}[!t]
\centering
\input{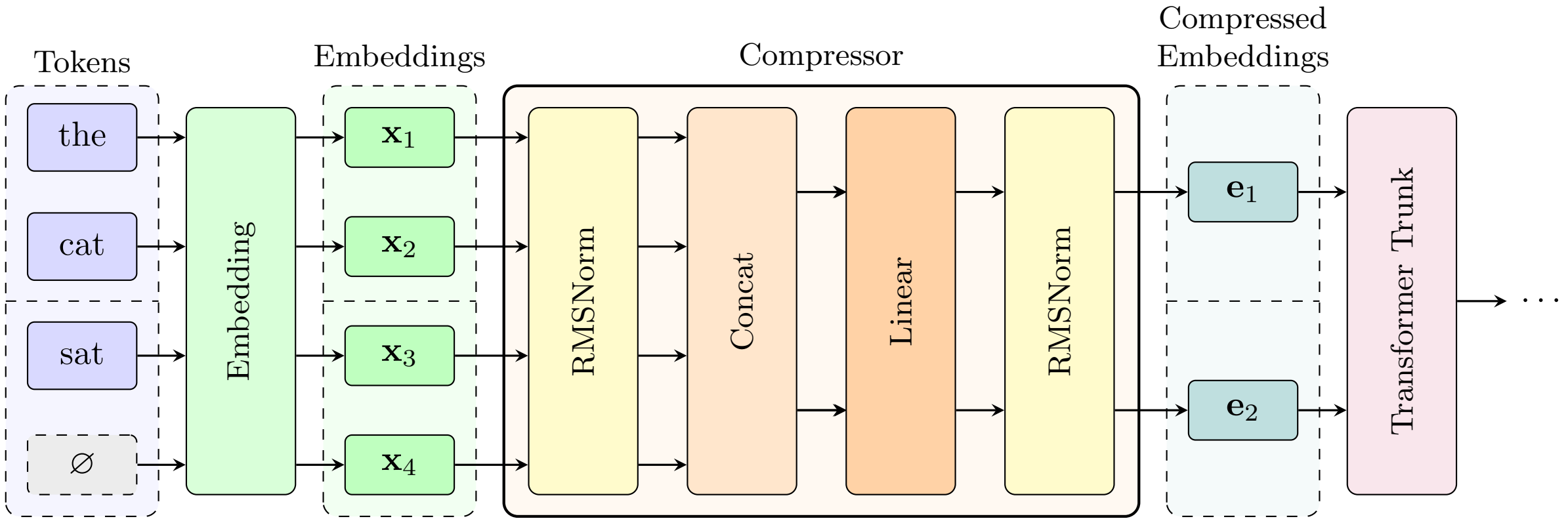} 
\caption{Sequence length compression at inference with compression factor $X=2$. Four tokens are grouped into two consecutive blocks of two tokens each. The first block contains the real tokens \textit{the} and \textit{cat}; the second block contains the real token \textit{sat} and a placeholder embedding $\varnothing$, which pads the input to the nearest block boundary. Each block is processed by an identical compressor module, producing a single compressed embedding $\mathbf{e}_1$ and $\mathbf{e}_2$ respectively. All four input embeddings of dimension $h$ are passed through a RMSNorm, each pair is concatenated to $2h$, projected back to $h$ by a learned linear layer, and passed through a second RMSNorm. The two compressed embeddings are then passed to the transformer trunk.}
\label{fig:compression_diagram}
\end{figure}

\subsection{Inference Mechanism}
\label{sec:inference_mechanism}

Our method inserts a lightweight compressor between the embedding lookup and the first transformer block. Given an input sequence of length $T$ and a compression factor $X$, the compressor maps the sequence to a compressed sequence of length $T_X = T/X$. Each block of $X$ consecutive token embeddings is first normalized, then concatenated along the feature dimension into a vector of size $X \cdot h$, projected back to the model dimension $h$ by a bias-free linear layer, and normalized once more, yielding one super-embedding per block (\cref{fig:compression_diagram}). Because every block is processed independently and identically, the module introduces no interaction between blocks; all cross-block information flow is the exclusive job of the unchanged attention mechanism. The transformer trunk itself, including RoPE, which now simply sees $T_X$ consecutive positions, is left untouched, and the compressor adds only $X \cdot h^2$ parameters for the projection plus $2h$ for the two RMSNorm scales, staying under 3\% of the total parameter count at all scales and compression factors we evaluate (\cref{app:param_overhead} lists the exact counts). For training, the projection is initialized so that each of the $X$ input sub-vectors contributes through a scaled identity block $\frac{1}{\sqrt{X}} I_h$, which makes the initial super-embedding a variance-preserving scaled mean of its constituent embeddings.

During autoregressive decoding, the final block is usually only partially filled. At generation step $t$, the final block contains $r = t \bmod X$ real tokens and is incomplete whenever $r > 0$; the block is then padded with $X - r$ placeholder embeddings up to the block size, compressed, and run through the trunk like any other position. For the placeholder we reuse the embedding of a reserved token ID that never occurs in real text (the final vocabulary token of the Llama~3 tokenizer), so the placeholder requires no new parameter, inherits the standard initialization and learning rate, and cannot collide with actual content. After the model samples the next token, the token is placed into the current block and the block is re-compressed. As long as a block is not yet full, the KV-cache entry at that position is simply overwritten by the new compressed representation; the cache position only advances once a block is complete. Prefill supports arbitrary input lengths in the same way: a trailing block that is not full is padded with placeholders to the next block boundary before compression. This reduces the engine-side changes to a bookkeeping rule for when to advance the cache position, which is why the method runs in a framework like vLLM with only a modified input-preparation layer: token sequences are regrouped into blocks before submission, while the attention kernel, KV-cache layout, and paged attention remain entirely standard. No custom kernels are needed at inference time.

Finally, part of the compressor's cost can be removed in inference. Since the first RMSNorm acts on each token embedding independently, it can be merged into the embedding lookup, which saves a small amount of compute in every compressed model, while the projection and the second RMSNorm remain part of the forward pass. In the $X{=}1$ baseline, where the ``compression'' is a per-token linear transformation with no cross-token interaction, the entire module (norm, projection, norm) collapses into the embedding this way. The $X{=}1$ model therefore runs exactly as fast as the standard baseline, which makes it a fair control for inference comparisons.

\subsection{Training Construction}
\label{sec:training_construction}

\begin{figure}[!h]
\centering
\resizebox{\textwidth}{!}{%
\input{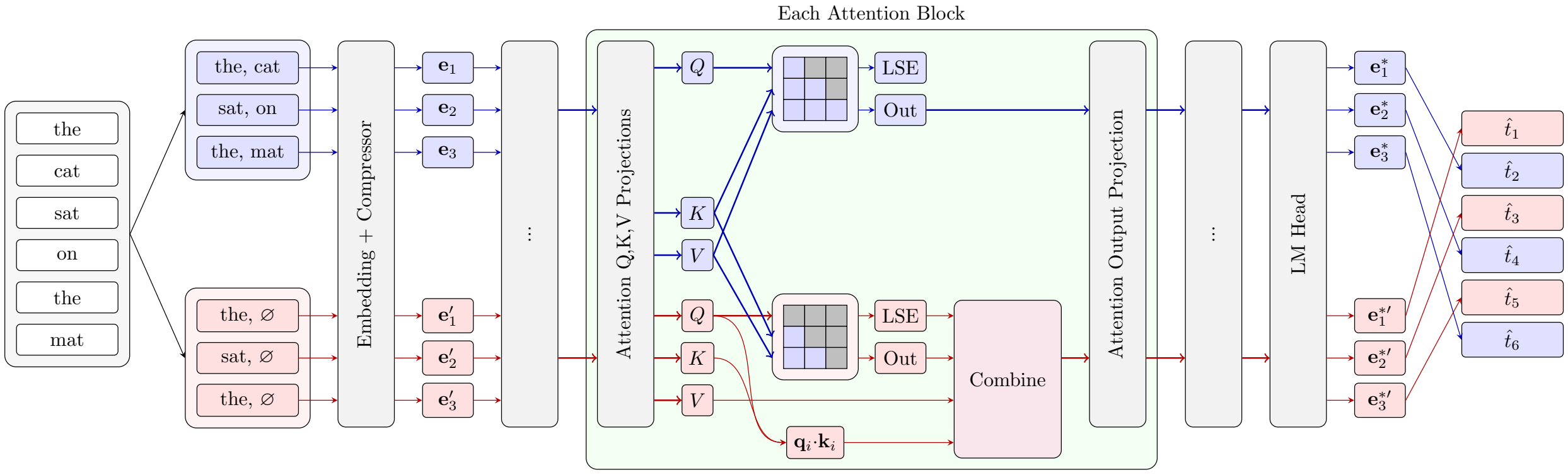}
}
\caption{Training construction for $X=2$ sequence compression. The input sequence of six tokens is split into two parallel sequences: a full-block sequence (blue) where each block contains two real tokens, and a partial-block sequence (red) where each block contains one real token and one placeholder $\varnothing$. Both sequences are compressed and processed through the transformer trunk. In the attention layer, the full-block sequence uses standard causal masking. The partial-block sequence computes attention using its own queries against the full-block keys and values, with diagonal blocks additionally masked out, removing the self-position contribution. A cheap dot-product correction then adds back the self-block attention using the partial-block sequence's own keys and values, combined with the FlashAttention LSE output via numerically stable merging. Together the two sequences predict all six original token positions exactly once, covering the complete training signal with total attention compute $O(T^2/X)$, strictly less than uncompressed training.}
\label{fig:training_construction}
\end{figure}

Training must prepare the model for every block fullness it will encounter at inference, and this is where a naive approach breaks down. If we compressed each training sequence only in its fully-blocked form, the model would never see the partial blocks that occur at every non-boundary generation step. Prior work on grouped and pooled representations has identified this train-inference mismatch as a significant source of quality degradation \citep{ho2024block,nawrot2022pooling,nawrot2024dmc}. The straightforward fix, materializing one training sequence for every state the decoder will encounter, is prohibitively expensive: covering all combinations of compressed position and block fullness requires on the order of $T$ sequences of length $T_X$, multiplying the linear cost terms by roughly $T/X$ relative to standard training.

We instead construct exactly $X$ sequences per training example: one full-block sequence, and $X{-}1$ partial-block sequences, where partial sequence $r$ ($r = 1, \ldots, X{-}1$) fills every block with $r$ real tokens followed by $X{-}r$ placeholders. A sequence whose blocks have fullness $r$ reproduces exactly the predictions that autoregressive decoding would emit in that state: from every block, it predicts the $(r{+}1)$-th token of that block. The full-block sequence ($r{=}X$) therefore predicts the first token following each completed block, while each partial sequence covers the tokens generated while the current block is still filling. Writing $\hat{t}_i$ for the prediction of the token following $t_i$, as in \cref{fig:training_construction}, the $X{=}2$ full-block sequence predicts $\hat{t}_2, \hat{t}_4, \ldots$ and the partial sequence predicts $\hat{t}_1, \hat{t}_3, \ldots$. Together, the $X$ sequences cover every prediction target of the original sequence exactly once, matching autoregressive decoding.

The $X$ sequences cannot simply be run as independent forward passes: in a partial sequence, every block would then attend over preceding partial blocks, whereas during decoding a partial block is always preceded by completed blocks. We therefore share computation across the sequences, exploiting the fact that completed blocks are identical in every configuration. The full-block sequence is processed with standard causal attention, and its keys and values provide the shared context for all other sequences. Each partial-block sequence then attends with its own queries against these shared full-block keys and values, with the diagonal blocks masked out, since the key-value pair at a query's own compressed position is derived from the full block and therefore does not match the partial content that the query encodes. The missing self-block contribution is computed separately, using each query against its own block's keys and values, and merged with the first part through the numerically stable log-sum-exp combination that FlashAttention uses for split KV inputs.

One small training-only change to the stock FlashAttention~2 (FA2) kernels is necessary. FA2 computes the log-sum-exp statistics but does not backpropagate through them, so we use a minimally modified version of the kernel whose backward pass propagates gradients through the merge. For additional efficiency, we further modify the FA2 kernel so that the shared keys and values are passed to the kernel once and internally broadcast over a compression-ratio dimension appended after the batch dimension, rather than being materialized $X$ times. The construction is correct without this memory-bandwidth optimization, but savings grow with $X$.

For every compressed position, the merged output is exactly the attention that decoding would compute at the corresponding state, with all preceding blocks complete and the current block partially filled. In total, the trunk processes $X$ sequences of length $T_X$: attention costs $X \cdot O(T_X^2) = O(T^2/X)$, strictly less than the $O(T^2)$ of uncompressed training, while feed-forward and projection layers cost $X \cdot O(T_X) = O(T)$, matching the baseline. The $X$ sequences act as a batch-dimension multiplier and map directly onto standard data- and tensor-parallel training, optionally allowing splitting subsequences into multiple minibatches to reduce VRAM usage of long sequences.

The compressor receives no special training treatment. It uses the same learning rate and weight decay as the rest of the model, so no additional hyperparameters are needed beyond $X$ itself.

\subsection{Composition with Per-Token KV Compression}
\label{sec:composition}

Sequence length compression and per-token KV compression act on orthogonal dimensions of the KV cache. Cache size scales with the number of positions $T$, the number of KV heads $n_{\text{kv}}$, and the head dimension $d$. Our method shrinks $T$ by $X$, GQA shrinks $n_{\text{kv}}$ by its head ratio $G$, and the two reductions compound multiplicatively, so a model with $X{=}2$ and $G{=}4$ obtains an $8\times$ smaller cache. The methods also act in different phases of inference. GQA improves only decode bandwidth, whereas sequence length compression additionally cuts prefill attention compute. The combination therefore yields prefill and decode gains that neither technique provides alone.

\subsection{Theoretical Compute Reductions}
\label{sec:theoretical_compute_reductions}

We derive the exact matmul-only FLOP counts of the baseline and the
compressed model for training, prefill, and decode in
\cref{app:theoretical_flops} and use the same notation here. Every total
decomposes into four components: the LM head, the compressor, the linear
costs (the FFN and the token-wise projections, proportional to the number of
processed positions), and the quadratic attention cost over causal
query--key pairs. \cref{tab:compute-reductions} lists the components
for both models in all three phases.

\begin{table}[!t]
\centering
\caption{Matmul-only FLOP components of the baseline and the compressed
model, per phase, from \cref{app:theoretical_flops}. $L = 4\,h\,d\,g +
6\,h\,u$ is the per-token linear cost of one transformer block; all trunk
entries carry the depth factor $n$.}
\label{tab:compute-reductions}
\small
\begin{tabular}{lccc}
\toprule
 & Prefill ($H{=}0$) & Decode ($T{=}1$) & Training \\
\midrule
\multicolumn{4}{c}{\textbf{Baseline}}\\
\midrule
Linear (FFN, projections) & $nTL$ & $nL$ & $nTL$ \\
Attention (quadratic) & $2dn_qT(T{+}1)$ & $4dn_q(H{+}1)$ & $2dn_qT(T{+}1)$ \\
Compressor & -- & -- & -- \\
LM head & $2hv$ & $2hv$ & $2Thv$ \\
\midrule
\multicolumn{4}{c}{\textbf{Compressed}}\\
\midrule
Linear (FFN, projections) & $n(T/X)L$ & $nL$ & $nTL$ \\
Attention (quadratic) & $2dn_qT(T{+}X)/X^2$ & $4dn_q(H{+}X)/X$ & $2dn_qT(T{+}X)/X$ \\
Compressor & $2Th^2$ & $2Xh^2$ & $2XTh^2$ \\
LM head & $2hv$ & $2hv$ & $2Thv$ \\
\bottomrule
\end{tabular}
\end{table}

The LM head is identical in both models in every phase, so it cancels in any
comparison, and we focus on the linear and attention components.

In prefill, the linear costs shrink by exactly $X$ and the attention costs by approximately $X^2$, because $\tfrac{T(T+X)}{X^2} \to T^2/X^2$ for $T \gg X$. Ignoring the compressor costs, the prefill speedup therefore
interpolates between $X$ for short sequences, where the linear costs
dominate, and $X^2$ for long sequences, where attention dominates.

In training, the construction (\cref{sec:training_construction}) processes
$X$ sequences of length $T/X$, so the linear costs match the baseline while
the attention costs shrink by approximately $X$ for $T \gg X$, recovering
the $O(T^2/X)$ total attention cost. The backward pass scales all terms by
the same factor and does not affect the ratio, so, ignoring the compressor
costs, the training speedup interpolates between $1$ for short sequences and
$X$ for long sequences.

In decode, the linear costs are unchanged and the attention costs drop by
approximately $X$ for $H \gg X$, so ignoring the compressor costs, the
per-step compute saving is approximately $X$ on the attention term; the
compressor costs have no baseline counterpart and are constant per step.

During decode, the model generates one token at a time and is typically
memory-bandwidth bound rather than compute bound. The primary benefit of
sequence length compression during decode is the reduction of KV cache size by
factor $X$, which allows the serving engine to fit more sequences into
available VRAM and increases batch sizes, translating directly to higher
decode throughput. This effect compounds multiplicatively with GQA and other
per-token KV compression methods as described in \cref{sec:composition}.

\section{Experimental Setup}

We train models at three scales: 79M, 234M, and 537M non-embedding parameters. Parameter counts exclude embeddings following standard practice. For each scale we train a standard MHA baseline, a modified MHA baseline with compression ratio $1\times$ (the MHA $1\times$ control) to isolate the effect of the new architectural components, GQA baselines at 2:1, 4:1, and 8:1 head ratios, and six compression configurations: $2\times$ compression using MHA and GQA ratios of 2:1 and 4:1; $4\times$ compression using MHA and a GQA ratio of 2:1; and $8\times$ compression using MHA. All models are trained on DCLM-baseline \citep{li2024datacomp} with a token budget of $20\times$ non-embedding parameter count. Training uses AdamW with a cosine learning rate schedule. Learning rates are selected per scale by a sweep on the standard MHA baseline and transferred to all other configurations at that scale, which may mildly disadvantage configurations whose optimal learning rate differs, so reported quality differences are conservative under this protocol. Full hyperparameter details are given in \cref{app:setup}.

Training throughput measurements are performed using the same training pipeline on a cluster of 8 H100 (80~GB HBM3) GPUs; details are given in \cref{app:training_hardware}. Throughput measurements at 7B parameter scale use randomly initialized weights, which do not affect throughput since it is determined entirely by architecture and hardware. Inference throughput measurements for models up to 537M parameters use a single A100 (40~GB); measurements at 7B parameter scale use a single H200 (141~GB). All throughput measurements use vLLM \citep{kwon2023vllm} with no custom kernel modifications; full inference measurement details are given in \cref{app:inference_hardware}.

\section{Results}


\subsection{Quality Across Model Scales and Compression Ratios}
\label{sec:results_quality}

\begin{figure}[!t]
\centering
\includegraphics[width=\textwidth]{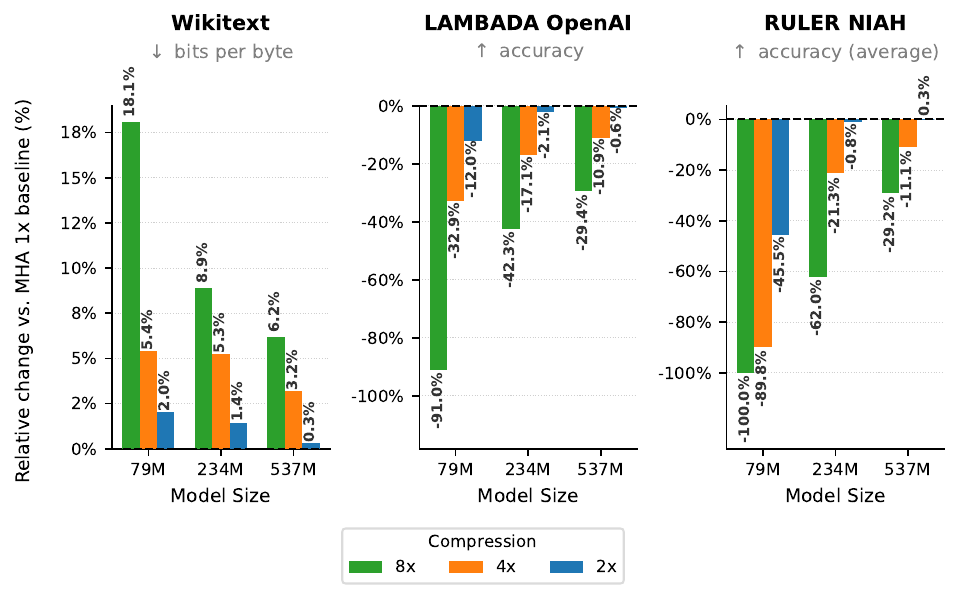}
\caption{Benchmark metric changes of compressed models relative to the MHA $1\times$ baseline. Each bar shows $(\text{model} - \text{baseline}) / \text{baseline} \times 100\%$ on the same probe set. Arrows indicate the better direction: Wikitext bits per byte ($\downarrow$ lower is better), Lambada OpenAI accuracy ($\uparrow$ higher is better), and RULER needle-in-a-haystack accuracy ($\uparrow$ higher is better). NIAH accuracy is an unweighted average over all eight subtasks and over the evaluated context lengths 1024, 2048, 4096, and 8192. Each panel shows all compression ratios ($2\times$, $4\times$, $8\times$) at the three model scales. Full per-benchmark tables are given in \cref{app:full_benchmarks}.}
\label{fig:compression_degradation}
\end{figure}

\begin{table}[!t]
\centering
\caption{Full benchmark results at 537M non-embedding parameters. Wiki: Wikitext bits per byte (lower is better); Lmbd: Lambada OpenAI accuracy; HS, PIQA, ARC-E, ObQA, SciQ: normalized accuracy on HellaSwag, PIQA, ARC-Easy, OpenBookQA, and SciQ; NIAH: RULER needle-in-a-haystack accuracy averaged over all eight subtasks and context lengths 1024--8192. Full benchmark descriptions in \cref{app:full_benchmarks}.}
\label{tab:benchmarks_537}
\small
\begin{tabular}{lcccccccc}
\toprule
Model & Wiki $\downarrow$ & Lmbd $\uparrow$ & HS $\uparrow$ & PIQA $\uparrow$ & ARC-E $\uparrow$ & ObQA $\uparrow$ & SciQ $\uparrow$ & NIAH $\uparrow$ \\
\midrule
MHA & \textbf{0.867} & 40.8\% & 38.7\% & 66.4\% & 47.1\% & 29.8\% & 71.3\% & 44.7\% \\
MHA $1\times$ & 0.868 & \textbf{41.1\%} & 39.0\% & 67.2\% & \textbf{48.7\%} & \textbf{30.8\%} & 71.8\% & 45.2\% \\
GQA2 $1\times$ & 0.870 & 40.1\% & 38.9\% & 67.2\% & \textbf{48.7\%} & 29.4\% & 69.4\% & 43.3\% \\
GQA4 $1\times$ & 0.870 & 40.3\% & 38.3\% & 66.9\% & 46.9\% & 30.4\% & 70.5\% & 42.7\% \\
GQA8 $1\times$ & 0.876 & 39.6\% & 38.2\% & 66.6\% & 46.4\% & 28.8\% & 73.1\% & \textbf{45.4\%} \\
\rowcolor{blue!20} MHA $2\times$ & 0.871 & 40.9\% & \textbf{40.1\%} & 66.6\% & 48.2\% & 29.6\% & \textbf{73.5\%} & \textbf{45.4\%} \\
GQA2 $2\times$ & 0.872 & 40.6\% & 39.8\% & \textbf{67.4\%} & 47.9\% & 29.4\% & 72.1\% & 43.9\% \\
GQA4 $2\times$ & 0.878 & 39.7\% & 39.5\% & 67.2\% & 47.6\% & 28.8\% & 72.7\% & 44.2\% \\
MHA $4\times$ & 0.896 & 36.6\% & 38.7\% & 65.9\% & 48.1\% & 28.2\% & 69.7\% & 40.2\% \\
GQA2 $4\times$ & 0.900 & 35.7\% & 38.6\% & 65.8\% & 47.0\% & 28.0\% & 71.3\% & 35.8\% \\
MHA $8\times$ & 0.922 & 29.1\% & 36.2\% & 66.4\% & 47.0\% & 29.2\% & 65.4\% & 32.0\% \\
\bottomrule
\end{tabular}
\end{table}

We evaluate quality with the EleutherAI LM Evaluation Harness \citep{eval-harness} on Wikitext, Lambada OpenAI, HellaSwag, PIQA, ARC-Easy, OpenBookQA, SciQ, and RULER needle-in-a-haystack. From this suite, \cref{fig:compression_degradation} highlights three metrics: Wikitext bits per byte as the general language-modeling measure, and Lambada OpenAI accuracy and RULER needle-in-a-haystack accuracy as the probes most sensitive to compression, since both test the ability to make use of long-range context; for comparability across scales, the figure reports each highlighted metric as relative change against the MHA $1\times$ baseline at the same scale. \cref{tab:benchmarks_537} reports the complete suite at 537M as raw values, and \cref{app:full_benchmarks} gives the remaining scales. The largest relative changes outside the highlighted metrics are small: OpenBookQA accuracy drops from 30.8\% to 29.6\% and ARC-Easy from 48.7\% to 48.2\% at $2\times$ compression, and neither scales with compression ratio (OpenBookQA reads 28.2\% at $4\times$ and 29.2\% at $8\times$), so the suite shows no compression-correlated pattern beyond the highlighted metrics.

At 537M parameters, $2\times$ compression is at near parity with the baseline on all three metrics (Wikitext $+0.3\%$, Lambada $-0.6\%$, NIAH $+0.3\%$; \cref{tab:benchmarks_537}), and the relative change shrinks consistently as models grow. At $8\times$ compression, the Wikitext penalty falls from $18.1\%$ at 79M to $8.9\%$ at 234M and $6.2\%$ at 537M; on Lambada, the drop shrinks from $-91\%$ to $-29\%$ over the same range, and NIAH improves monotonically ($-100\% \rightarrow -62\% \rightarrow -29\%$). This holds at every compression ratio, so the quality cost of a fixed compression ratio decreases with model scale.

Degradation is not uniform across NIAH subtasks: it concentrates on \texttt{niah\_single\_3}, with a smaller contribution from \texttt{niah\_single\_2}, while the compressed models lose least on \texttt{niah\_multivalue}, where at 537M they even outperform the baseline. This drives the single positive entry in the figure, the $+0.3\%$ NIAH value for $2\times$ at 537M, which we report as measured; the near-parity claim therefore holds on the task-and-length average rather than per subtask (per-subtask values in \cref{app:niah_subtasks}).

\subsection{Inference Throughput}
\label{sec:results_inference}

\begin{figure*}[!t]
\centering
\includegraphics[width=\textwidth]{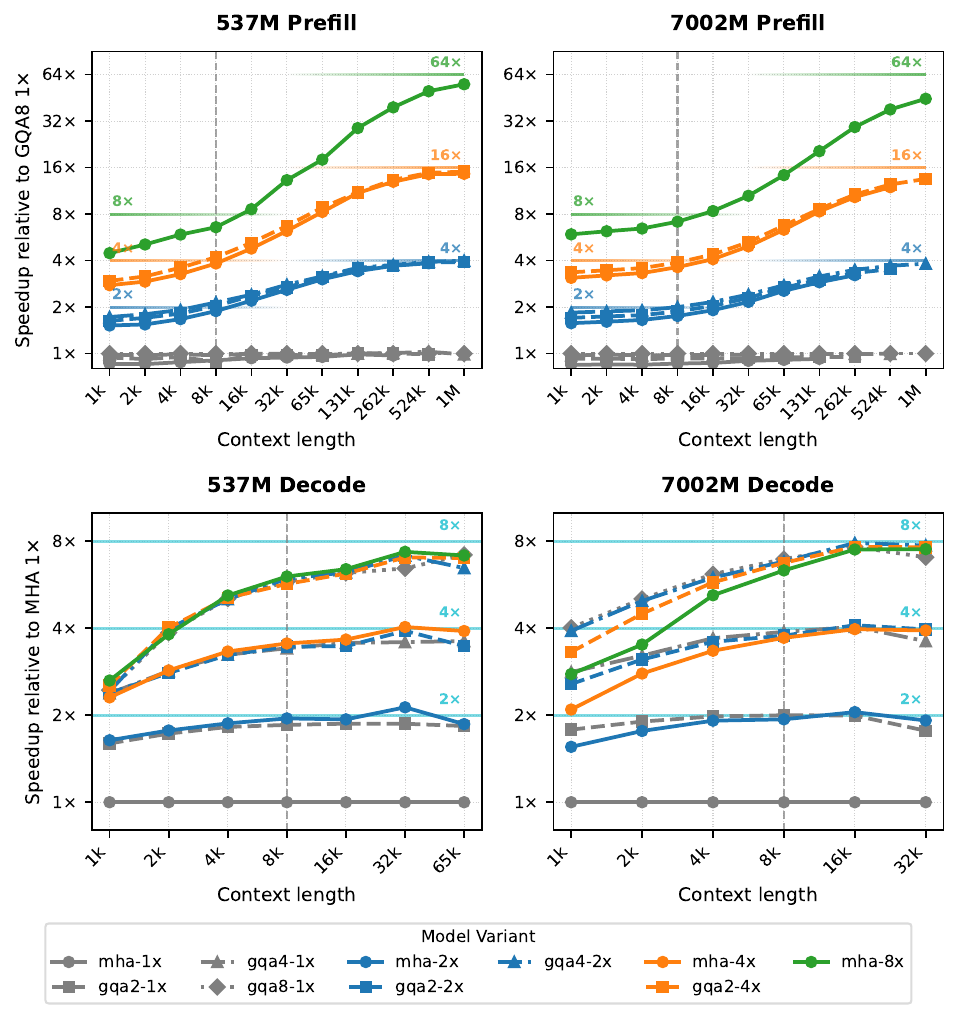}
\caption{Inference throughput speedups measured using vLLM, at 537M on a single A100 (40 GB) and at 7B on a single H200 (141 GB), as a function of context length. Top row: prefill speedup relative to the GQA 8:1 baseline at the same scale. Bottom row: decode speedup relative to the MHA $1\times$ baseline at the same scale. All models use randomly initialized weights, which do not affect throughput since it is determined entirely by architecture and hardware. Decode results are reported only for context lengths at which the MHA baseline fits at least four sequences in parallel (\cref{app:inference_hardware}). The vertical line marks the maximum trained context length (8192 tokens); throughput is measured beyond it.}
\label{fig:inference_speedup}
\end{figure*}

We measure prefill and decode throughput for all trained compression configurations and GQA baselines at 537M (single A100 40 GB) and 7B (single H200 141 GB); the serving stack uses stock attention and sampling kernels, with only the input-preparation logic adapted to our mechanism (\cref{fig:inference_speedup}). Because dense-model throughput is independent of weight values, the 7B measurements with randomly initialized weights are exact architectural measurements (\cref{app:inference_hardware}).

Prefill speedups follow the interpolation predicted in \cref{sec:theoretical_compute_reductions} at medium to long context, reaching $X$ between 8k and 16k and rising toward $X^2$ as the quadratic attention term dominates. The $8\times$ configuration at 7B, for example, accelerates from $5.9\times$ at 1k context to $44.6\times$ at 1M context against the GQA 8:1 baseline. Across all configurations, the compression factor is the only deciding variable for prefill speedup: at a given $X$ and context length, the measured speedup is essentially unchanged by which GQA ratio runs underneath, so the two savings compose without interference.

At decode, configurations with the same total KV-cache reduction ($X \cdot G$) converge to the same throughput at long context, exactly as the theoretical cost model predicts: GQA 8:1, GQA 4:1 with $X{=}2$, GQA 2:1 with $X{=}4$, and $X{=}8$ with full MHA all cluster around $7\times$ at 32k--65k context at 537M. Compressed configurations therefore gain parity with cache-matched GQA on decode throughput while retaining their prefill advantage. At short context, decode speedups fall short of the cache-reduction ratio for all configurations, including pure GQA; the speedups converge to the cache-reduction ratio as context grows.

\subsection{Training Throughput}
\label{sec:results_training}

\begin{figure}[!t]
\centering
\includegraphics[width=\textwidth]{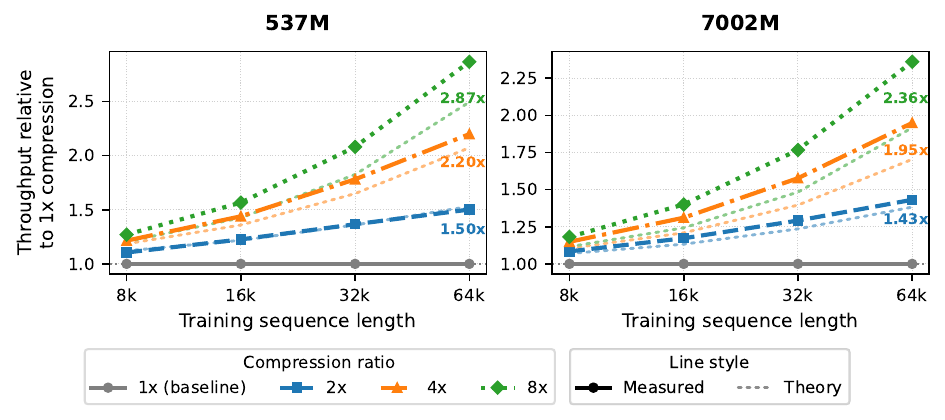}
\caption{Training throughput at 537M (left) and 7B (right) on 8 H100 (80~GB) of compressed models compared to the MHA $1\times$ baseline, measured with the full training pipeline (\cref{app:training_hardware}). Dashed thin lines show the theoretical FLOP ratio from \cref{sec:theoretical_compute_reductions}. The 7B measurements use randomly initialized weights, which do not affect throughput since it is determined entirely by architecture and hardware.}
\label{fig:training_throughput}
\end{figure}

We measure training throughput with the full training pipeline on 8 H100 (80~GB) GPUs for all compression configurations at 537M and 7B, across training sequence lengths from 8k to 64k tokens (\cref{app:training_hardware}). Speedups are reported relative to the MHA $1\times$ baseline at the same sequence length and visualized in \cref{fig:training_throughput}. As in the inference measurements, the 7B models use randomly initialized weights, which do not affect throughput.

Measured speedup grows with sequence length toward $X$: attention FLOPs shrink by approximately $X$ under the training construction while the linear terms are unchanged (\cref{sec:theoretical_compute_reductions}), so the quadratic share of the step grows with sequence length and the saving grows with it. At 537M, $2\times$ compression accelerates from $1.11\times$ at 8k to $1.50\times$ at 64k, and $8\times$ compression from $1.27\times$ to $2.87\times$; at 7B, $8\times$ compression reaches $2.36\times$ at 64k.

The dashed thin lines show the theoretical FLOP ratio, which assumes the same MFU for both models. Measured speedups track the theoretical line closely at $2\times$ and sit above it at $4\times$ and $8\times$, with the gap growing with sequence length ($8\times$ at 537M: $2.87\times$ measured vs.\ $2.50\times$ theoretical at 64k). The excess is consistent with a rising MFU: attention kernels run at lower hardware efficiency than the FFN GEMMs, so shrinking the attention share raises the utilization of the remaining compute, an effect the FLOP model does not capture.

$X$-fold compression at an $X$-fold longer training sequence runs at approximately baseline tokens per second: at 537M, the $8\times$ configuration trains 64k-token sequences at 632k tokens/s, within 6\% of the baseline's 672k tokens/s at 8k (\cref{app:training_speedup} lists raw throughputs).

\subsection{Quality-Throughput Trade-off}
\label{sec:results_pareto}

\begin{figure}[!t]
\centering
\includegraphics[width=\textwidth]{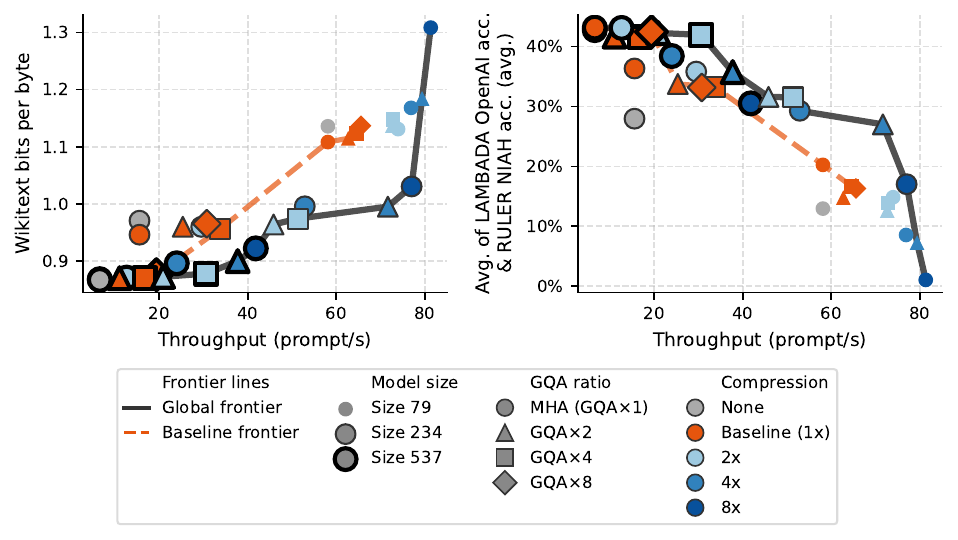}
\caption{Quality versus inference throughput for all trained models at 79M, 234M, and 537M: MHA baseline, $1\times$ control, GQA 2:1/4:1/8:1, compressed ($X{=}2/4/8$), and stacked configurations. Throughput is end-to-end request throughput in requests per second at 4096 input and 512 output tokens, measured in vLLM on a single A100 (40~GB) with the standard serving configuration of \cref{app:inference_hardware}, so all points are directly comparable. Left: Wikitext bits per byte (lower is better). Right: mean accuracy over Lambada OpenAI and RULER NIAH (averaged over subtasks and context lengths 1024--8192). All quality values are measured on the trained models.}
\label{fig:pareto}
\end{figure}

\cref{fig:pareto} combines the quality results with the throughput results into a single trade-off view: every point is a trained model placed at its measured quality and its measured request throughput at a prefill-heavy operating point (4096 input, 512 output tokens). The figure shows the complete training grid, including the GQA baselines, which are trained under the identical recipe.

The compressed configurations push the Pareto frontier on both panels. At fixed scale, increasing $X$ trades a small amount of quality for a large gain in requests per second, and the frontier formed by the compressed points dominates the region occupied by the smaller uncompressed baselines.

\subsection{Structure of the Learned Compressor}
\label{sec:results_compressor}

\begin{figure}[!t]
\centering
\includegraphics[width=\textwidth]{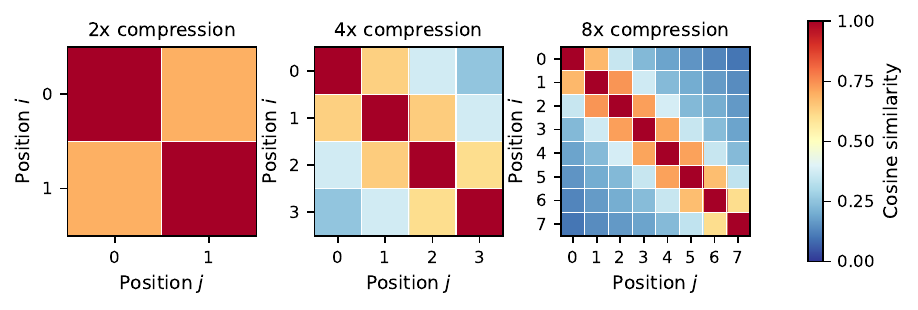}
\caption{Cosine similarity between compressed embeddings as a function of position within a block, for the trained 537M MHA models at $X{=}2$, $4$, and $8$ (left to right). The embedding of the token \emph{the} is placed at each block position in turn, the remaining embeddings of the block are set to zero, and the input passes through the post-embedding RMSNorm, the learned linear projection, and the post-compression RMSNorm, including both norms' learned scales. Entry $(i,j)$ then measures how similarly the compressor maps the same token depending on whether it sits at position $i$ or $j$ of the block.}
\label{fig:compressor_similarity}
\end{figure}

\cref{fig:compressor_similarity} probes what the learned projection does with its $X$ input slots. The structure is strongly position-dependent: adjacent positions within a block are mapped to similar directions (cosine $69\%$ at $X{=}2$, $60$--$64\%$ at $X{=}4$, $60$--$73\%$ at $X{=}8$), second neighbors drop to roughly $34$--$38\%$, and distant positions fall to $10$--$26\%$, decaying monotonically with separation. The learned matrix therefore does not implement static mean pooling, which is position-independent by construction; and since the initialization is exactly such a pooled average, the block structure is acquired during training rather than inherited from the initialization.

\section{Discussion}
\label{sec:discussion}

\paragraph{Fairness of the comparison}
The highlighted quality comparison in \cref{fig:compression_degradation} uses the modified MHA $1\times$ control as its reference. The control shares the identical architecture and training recipe at compression ratio $1\times$, so the comparison isolates the effect of compression from the overhead of the added module. It is also the stronger baseline: it outperforms the standard MHA baseline on almost all benchmarks, with the gap largest at the smaller scales (\cref{app:full_benchmarks} lists both comparisons for all scales and configurations).

\paragraph{Quality trend}
The central trend of \cref{sec:results_quality} is that the quality cost of a fixed compression ratio shrinks with model scale, consistently across all tested ratios and all three metrics. We expect the trade-off to keep improving beyond 537M parameters.

\paragraph{Limitations}
Every reported number comes from a single training run per configuration. Data order is fully deterministic and shared, and learning rate and token budget are matched. This supports the relative-comparison claims this paper makes; however, absolute numbers carry seed variance that we do not quantify. In particular, orderings between nearby points, such as adjacent configurations in \cref{fig:pareto}, should be read with this in mind, while the cross-scale dominance gaps are far larger than any plausible seed noise.

No competing sequence-reduction method is trained head-to-head under the same budget. Such a comparison would not isolate the mechanism: available methods either restructure generation around local decoders or upsampling paths, or compress a pretrained model post hoc, so they differ from our setting in architecture, training recipe, and compression interface simultaneously, and a quality difference would conflate these factors with compression itself. The quality comparison therefore runs against the MHA $1\times$ control and the trained GQA family under the identical recipe, and the cross-method claims of \cref{sec:related_work} rest on cost-surface arguments rather than measurements.

Quality claims are additionally scoped to the trained context range (up to 8192 tokens), for three reasons. Compute budget: larger models and larger token budgets were not affordable at this project's scale. Recipe validation: published context-extension recipes (continued training at longer context, RoPE scaling, and related techniques) are developed and validated on much larger models, and whether they transfer to sub-billion scale is unknown. Attribution: even with longer-context training at this scale, results could not be interpreted cleanly, since degradation could come from the model being too small or from an unvalidated recipe rather than from compression. Longer-context behavior is therefore explicitly future work.

\paragraph{Future work}
Three directions follow directly from the limitations:

\begin{enumerate}
    \item Larger scales and longer contexts, including validating context-extension recipes at small scale, would test whether the improving quality trend continues and whether the retrieval weaknesses narrow further. Beyond scaling, longer-context training could probe a mechanism that the present results do not contradict: the trunk attends over $T_X$ positions, each carrying the content of $X$ tokens, so each attention operation spans an $X$-fold larger stretch of the input. Degradation with context length is smooth and aggregate scores remain competitive at the trained maximum (\cref{app:niah_subtasks}), leaving open the possibility that sequence compression acts as an effective receptive-field extension at fixed position count.
    \item Richer compressors, replacing the norm-concat-project module with learned, adaptive, or recursive block merging, could address the weaknesses of the static design, but at the cost of diluting the FLOP savings.
    \item Finally, stacking with further orthogonal levers such as quantization, speculative decoding, and mixture-of-experts composes with sequence-length reduction by construction, since these methods reduce per-token cost while compression reduces the token count.
\end{enumerate}

\section{Conclusion}
\label{sec:conclusion}

This paper set out to answer a simple question: can a decoder-only LLM be pretrained to operate natively on a compressed sequence, including the tokens it generates, without restructuring the architecture around that choice? Our results show that it can, and that doing so requires far less than prior work assumed. A single normalization-projection module at the model input, trained end-to-end with the standard recipe, turns an unchanged transformer trunk into a compressed-sequence model: no local decoder, no upsampling path, no frozen base model, no recovery mechanism, and no custom inference kernels.

The training scheme covers every autoregressive decoding state exactly once, so there is no train-inference mismatch. Compression uses the same learning rate and weight decay as the rest of the model and introduces no new hyperparameters beyond $X$ itself: it trains stably out of the box at every tested ratio and scale.

At 537M parameters, $2\times$ compression is at near parity, and the cost of any fixed compression ratio shrinks consistently as models grow. Sequence compression accelerates prefill, decode, and training simultaneously, with prefill speedups scaling from $X$ at moderate context and approaching $X^2$ at 1M context, decode throughput on par with cache-matched GQA while retaining the prefill advantage, and training speedups that track the theoretical FLOP ratio and exceed it at higher compression ratios. The KV-cache saving stacks multiplicatively with GQA, reaching combined reductions of $4\times$ and $8\times$, and the method remains compatible with other efficiency techniques, since the trunk is left untouched.

Our quality evidence covers models of up to 537M parameters with an 8192-token context, trained on a token budget of $20\times$ the non-embedding parameter count. Within this range, larger models sustain higher compression ratios at a shrinking quality cost, and the trend is consistent across all tested configurations. Since the construction is minimal, these results indicate that sequence length is not a fixed property of a language model but a degree of freedom that can be trained directly, and an under-utilized efficiency lever that shortens every part of the network at once.

\bibliographystyle{plainnat}
\bibliography{references}

\newpage
\appendix

\section{Parameter Overhead of the Compressor}
\label{app:param_overhead}

The compressor adds $X \cdot h^2$ parameters for the bias-free projection from $Xh$ to $h$ and $2h$ parameters for the two RMSNorm scales. \cref{tab:param_overhead} lists the exact counts per scale and compression factor for MHA model variants; the worst case is $X{=}8$ at 536.8M, adding 2.6\% of the baseline total parameter count.

\begin{table}[h]
\centering
\caption{Parameter overhead of the sequence length compression module relative to the MHA baseline.}
\label{tab:param_overhead}
\small
\begin{tabular}{lr rrrrr}
\hline
Scale & $X$ & Projection ($Xh^2$) & Norm scales ($2h$) & Added & New total & \% of total \\
\hline
79.3M  & 1 & 262,144   & 1,024 & 263,168   & 145,233,408 & 0.18\% \\
79.3M  & 2 & 524,288   & 1,024 & 525,312   & 145,495,552 & 0.36\% \\
79.3M  & 4 & 1,048,576 & 1,024 & 1,049,600 & 146,019,840 & 0.72\% \\
79.3M  & 8 & 2,097,152 & 1,024 & 2,098,176 & 147,068,416 & 1.45\% \\
\hline
234.1M & 1 & 1,048,576 & 2,048 & 1,050,624 & 366,496,768 & 0.29\% \\
234.1M & 2 & 2,097,152 & 2,048 & 2,099,200 & 367,545,344 & 0.57\% \\
234.1M & 4 & 4,194,304 & 2,048 & 4,196,352 & 369,642,496 & 1.15\% \\
234.1M & 8 & 8,388,608 & 2,048 & 8,390,656 & 373,836,800 & 2.30\% \\
\hline
536.8M & 1 & 2,359,296 & 3,072 & 2,362,368  & 736,141,824 & 0.32\% \\
536.8M & 2 & 4,718,592 & 3,072 & 4,721,664  & 738,501,120 & 0.64\% \\
536.8M & 4 & 9,437,184 & 3,072 & 9,440,256  & 743,219,712 & 1.29\% \\
536.8M & 8 & 18,874,368 & 3,072 & 18,877,440 & 752,656,896 & 2.57\% \\
\hline
\end{tabular}
\end{table}


\section{Experimental Setup Details}
\label{app:setup}

This appendix documents the full experimental configuration: model sizes, the baseline architecture, training hyperparameters, the learning rate sweep procedure, the baselines, and all trained compression configurations.

\subsection{Model Sizes}

All parameter counts exclude embedding parameters. ``Non-embedding parameters'' comprises all transformer blocks, the output RMSNorm, and the LM head. The token budget is $20\times$ the exact non-embedding parameter count, rounded to the nearest multiple of the total batch size (524,288 tokens).

\begin{table}[h]
\centering
\caption{Model sizes and token budgets.}
\label{tab:setup_sizes}
\small
\begin{tabular}{lrrr}
\toprule
Scale & Non-embedding params & Total params & Token budget \\
\midrule
79.3M  & 79,303,168  & 144,970,240 & 1,585,971,200 \\
234.1M & 234,112,000 & 365,446,144 & 4,682,416,128 \\
536.8M & 536,778,240 & 733,779,456 & 10,735,321,088 \\
\bottomrule
\end{tabular}
\end{table}

Head count follows \texttt{hidden\_dim} / 64 at all scales and in all layers; the MLP intermediate dimension follows $\lceil (8/3) \cdot \texttt{hidden\_dim} \rceil$ rounded up to the nearest multiple of 256.

\begin{table}[h]
\centering
\caption{Per-scale architecture dimensions.}
\label{tab:setup_arch}
\small
\begin{tabular}{lrrrr}
\toprule
Scale & Depth & Hidden dim & Heads & MLP intermediate \\
\midrule
79.3M  & 4  & 512  & 8  & 1536 \\
234.1M & 8  & 1024 & 16 & 2816 \\
536.8M & 12 & 1536 & 24 & 4096 \\
\bottomrule
\end{tabular}
\end{table}

Parameter counts for the compression models are listed in \cref{app:param_overhead}; the difference relative to the MHA baseline is under 3\% of total parameter count at any scale (worst case: $8\times$ compression at 536.8M, 2.6\% of total).

\subsection{Architecture Baseline (MHA)}

\begin{itemize}
    \item Tokenizer: Llama~3 tokenizer, vocabulary size 128256.
    \item Sequence length: 8192. Head dimension: 64.
    \item Biases: none, no bias terms anywhere in the model.
    \item Weight tying: untied (embedding and LM head are separate).
    \item Dropout: none.
\end{itemize}

Model structure:
\begin{itemize}
    \item Embedding
    \item \texttt{depth} $\times$ Block:
    \begin{itemize}
        \item $x = x + \text{attention}(\text{RMSNorm}(x))$
        \item $x = x + \text{mlp}(\text{RMSNorm}(x))$
    \end{itemize}
    \item RMSNorm, then LM head
\end{itemize}

Component details:
\begin{itemize}
    \item RMSNorm: trainable scale weights, $\epsilon = 10^{-5}$ (following Llama~3).
    \item Attention: linear Q, K, V projections from \texttt{hidden\_dim} to \texttt{num\_heads} $\times$ \texttt{head\_dim} (no bias); RoPE positional encoding with $\theta = 500$k, where the $\cos/\sin$ cache is computed once at the start of training at the full sequence length 8192 and sliced per batch, never recomputed during training; causal self-attention via FlashAttention~2 with softmax scale $1/\sqrt{\texttt{head\_dim}}$; linear output projection from \texttt{num\_heads} $\times$ \texttt{head\_dim} back to \texttt{hidden\_dim} (no bias).
    \item RoPE implementation follows the Llama~3 / HuggingFace Transformers standard recipe: $\text{inv\_freq} = 1.0 \,/\, \theta^{(\text{arange}(0, d, 2)/d)}$; positions expanded and multiplied with inv\_freq via a batched outer product; frequencies concatenated along the last dimension; $\cos$ and $\sin$ returned with the heads dimension expanded.
    \item MLP: SwiGLU via $\text{down}(\text{silu}(\text{up}_1(x)) \cdot \text{up}_2(x))$, where up$_1$ and up$_2$ both project from \texttt{hidden\_dim} to the intermediate dimension and down projects back to \texttt{hidden\_dim}, no bias terms.
\end{itemize}

\subsection{Training Configuration}

Optimizer: AdamW.
\begin{itemize}
    \item $\beta_1 = 0.9$, $\beta_2 = 0.95$, $\epsilon = 10^{-8}$.
    \item Weight decay $0.1$, applied to all parameters including the LM head and the embedding matrix, except RMSNorm scale weights (no biases exist in the model).
    \item Gradient clipping: global gradient norm rescaling with max norm 1.0, implemented as multiplying all gradients by $1/\max(1.0, \|\nabla\|_2)$, computed after gradient accumulation and before the optimizer step, applied to all parameters.
\end{itemize}

Batch size: 524,288 tokens (64 sequences of length 8192 per batch).

Learning rate schedule: linear warmup for 10\% of the token budget, then cosine decay to exactly 10\% of the peak learning rate at the final optimizer update step. The peak learning rate is determined per scale by the sweep described in \cref{app:setup_lr_sweep}.

\begin{table}[h]
\centering
\caption{Warmup at each scale (10\% of the token budget, rounded to the nearest multiple of the total batch size).}
\label{tab:setup_warmup}
\small
\begin{tabular}{lrr}
\toprule
Scale & Warmup steps & Warmup tokens \\
\midrule
79.3M  & 302   & 158,334,976 \\
234.1M & 893   & 468,189,184 \\
536.8M & 2,048 & 1,073,741,824 \\
\bottomrule
\end{tabular}
\end{table}

Weight initialization:
\begin{itemize}
    \item GPT-2 standard: 0.02 standard deviation for general weights.
    \item Residual projections (attention output projection and MLP down projection) scaled by $1/\sqrt{2 \cdot \texttt{depth}}$.
    \item The compressor projection is initialized so that each of the $X$ input sub-vectors contributes through a scaled identity block $\frac{1}{\sqrt{X}} I_h$, which makes the initial super-embedding a variance-preserving scaled mean of its constituent embeddings.
\end{itemize}

Training precision:
\begin{itemize}
    \item Master weights: float32.
    \item Forward pass activations: bfloat16.
    \item Gradients: float32.
    \item Optimizer states: float32.
\end{itemize}

Loss: per-token cross-entropy averaged over all tokens. No padding tokens occur in training since sequences are fully packed, so the mean requires no masking.

Dataset: DCLM-baseline \citep{li2024datacomp}, shuffled globally at the document level before packing. The Llama~3 BOS token (id 128000) is prepended to each document before packing; no EOS token is appended between documents. Each document is packed into a single sequence (truncated if necessary to fit), and each 8192-token sequence contains as many documents as needed to fill it. Documents are concatenated without cross-document attention masking; cross-document attention is deliberately not prevented during training.

Validation set: 1024 sequences of length 8192 held out from DCLM-baseline (8,388,608 tokens total). Each document is packed into a single sequence only, so training and validation sets share no intentionally placed documents. DCLM-baseline's own deduplication is relied upon and no additional deduplication was applied. Cross-split document duplication was not explicitly verified and cannot be fully ruled out, since DCLM-baseline is known to still contain some duplicate documents; this is noted as a minor limitation. The validation set is a fixed global holdout, identical across all runs.

Data order and token assignment are fully deterministic and fixed across all runs; seeds affect only weight initialization and do not influence data order.

Checkpoint selection: the final checkpoint at the end of training is always used for evaluation; no best-checkpoint selection is performed.

\subsection{Learning Rate Sweep (Standard MHA Only)}
\label{app:setup_lr_sweep}

\begin{table}[h]
\centering
\caption{Candidate learning rates and their exact representations as used in code.}
\label{tab:setup_lr_grid}
\small
\begin{tabular}{lrr}
\toprule
Name & Exact value & Approximate value \\
\midrule
$10^{-2}$     & $1.0 \cdot 10^{-2.0}$  & $1.000 \times 10^{-2}$ \\
$10^{-2.333}$ & $1.0 \cdot 10^{-7/3}$  & $4.642 \times 10^{-3}$ \\
$10^{-2.666}$ & $1.0 \cdot 10^{-8/3}$  & $2.154 \times 10^{-3}$ \\
$10^{-3}$     & $1.0 \cdot 10^{-3.0}$  & $1.000 \times 10^{-3}$ \\
$10^{-3.333}$ & $1.0 \cdot 10^{-10/3}$ & $4.642 \times 10^{-4}$ \\
$10^{-3.666}$ & $1.0 \cdot 10^{-11/3}$ & $2.154 \times 10^{-4}$ \\
$10^{-4}$     & $1.0 \cdot 10^{-4.0}$  & $1.000 \times 10^{-4}$ \\
\bottomrule
\end{tabular}
\end{table}

Procedure:
\begin{itemize}
    \item Initial scale (79.3M): a full grid search across the initial candidates $10^{-2}$, $10^{-2.333}$, $10^{-2.666}$, $10^{-3}$, and $10^{-3.333}$, covering the upper half of the grid. The candidate achieving the lowest validation loss is selected as the optimal learning rate for this scale.
    \item Subsequent scales (234.1M, 536.8M): starting from the optimal learning rate $P$ of the previous scale, the next lower grid point $L$ is evaluated. If $L$ yields a lower validation loss than $P$, the search continues downwards until the lowest validation loss is bracketed by two worse neighbors; if $P$ yields a lower validation loss than $L$, the search continues upwards until the minimum is bracketed.
\end{itemize}

The sweep selected $10^{-2.333}$ as the optimal learning rate at 79.3M, $10^{-2.666}$ at 234.1M, and $10^{-3}$ at 536.8M, each the minimum bracketed by two worse neighbors under the procedure above.

The chosen learning rate per scale is applied directly to all other configurations at that scale with no additional sweep; a single learning rate is used across all six compression configurations per scale. Seeds are fixed across all runs and model sizes: every run uses seed 3183.

\subsection{Baselines}

Five baseline configurations are trained per model size:
\begin{itemize}
    \item Standard MHA: the clean Llama3-style architecture described above, used as the primary quality reference. This is not a separate training run: it is directly reused from the learning rate sweep run with the winning learning rate and seed 3183, which was already trained to the full token budget.
    \item MHA $1\times$ control: the same architecture as the compression models with compression ratio $1\times$ (i.e., no compression). This baseline isolates the effect of the new architectural components from the compression itself, and allows fair quality comparison against either baseline depending on which is stronger. Trained with seed 3183 and the winning learning rate.
    \item GQA baselines: GQA2, GQA4, and GQA8 under $1\times$ compression, i.e., the same architecture with compression ratio $1\times$ and GQA. This gives a fair, trained GQA baseline to compare sequence length compressed models against.
\end{itemize}

\subsection{Compression Configurations}

One specific model variant is used, evaluated across a grid of sequence length compression ratios and GQA ratios, giving the six configurations per model size listed in \cref{tab:setup_configs}.

\begin{table}[h]
\centering
\caption{The six compression configurations per model size.}
\label{tab:setup_configs}
\small
\begin{tabular}{ccc}
\toprule
Sequence length compression & GQA ratio & Combined KV compression \\
\midrule
$2\times$ & $1\times$ (MHA) & $2\times$ \\
$2\times$ & $2\times$ & $4\times$ \\
$2\times$ & $4\times$ & $8\times$ \\
$4\times$ & $1\times$ (MHA) & $4\times$ \\
$4\times$ & $2\times$ & $8\times$ \\
$8\times$ & $1\times$ (MHA) & $8\times$ \\
\bottomrule
\end{tabular}
\end{table}

\section{Training Throughput Measurement Details}
\label{app:training_hardware}

All training throughput measurements were performed using the same training pipeline used for quality evaluation, ensuring that reported throughput figures reflect realistic training conditions rather than a stripped-down microbenchmark. Measurements were conducted on a cluster of 8 H100 (80~GB HBM3) GPUs interconnected with NVLink.

Training uses Distributed Data Parallel (DDP) with each GPU holding a full copy of the model in memory and a ZeRO-2 AdamW optimizer. All runs use gradient checkpointing at the per-layer granularity and chunked cross-entropy loss via the Liger kernel. These settings are held constant across all model sizes and compression configurations.

The total batch size is 524,288 tokens in all cases, distributed evenly across 8 GPUs. At each sequence length, this yields the following per-GPU batch sizes: 8 sequences at 8k tokens, 4 sequences at 16k tokens, 2 sequences at 32k tokens, and 1 sequence at 64k tokens. These per-GPU batch sizes are identical across all compression configurations and model sizes, ensuring a fair comparison.

Throughput is reported in input tokens per second, where the token count refers to the original uncompressed sequence length. Speedup figures are computed relative to the MHA $1\times$ baseline at the same sequence length on the same hardware. The 7B measurements use randomly initialized weights; throughput is entirely determined by architecture and hardware and is independent of weight values.

\section{Raw Training Throughputs}
\label{app:training_speedup}

\cref{tab:training_throughput_raw} lists the raw training throughputs underlying \cref{fig:training_throughput}, in input tokens per second (counted at the original, uncompressed sequence length) on 8 H100 (80~GB), measured with the full training pipeline described in \cref{app:training_hardware}. Speedups in the main text are computed relative to the MHA $1\times$ baseline at the same sequence length.

\begin{table}[h]
\centering
\caption{Raw training throughput in k tokens/s at 537M and 7B non-embedding parameters on 8 H100 (80~GB).}
\label{tab:training_throughput_raw}
\small
\begin{tabular}{lcccc}
\toprule
 & 8k & 16k & 32k & 64k \\
\midrule
\multicolumn{5}{c}{537M}\\
\midrule
MHA $1\times$ (baseline) & 671.9 & 517.9 & 356.0 & 220.4 \\
MHA $2\times$ & 742.5 & 634.9 & 486.3 & 331.1 \\
MHA $4\times$ & 815.9 & 745.4 & 634.0 & 484.6 \\
MHA $8\times$ & 853.4 & 810.9 & 740.7 & 632.0 \\
\midrule
\multicolumn{5}{c}{7B}\\
\midrule
MHA $1\times$ (baseline) & 69.0 & 56.6 & 41.8 & 27.7 \\
MHA $2\times$ & 74.8 & 66.4 & 54.0 & 39.7 \\
MHA $4\times$ & 79.2 & 74.2 & 66.0 & 54.0 \\
MHA $8\times$ & 81.5 & 79.2 & 73.9 & 65.4 \\
\bottomrule
\end{tabular}
\end{table}

\section{Inference Throughput Measurement Details}
\label{app:inference_hardware}

Inference throughput measurements use vLLM with no custom kernel modifications. The inference kernel is auto-selected by vLLM based on hardware. For models up to 537M parameters, measurements are performed on a single A100 (40~GB VRAM). For the 7B parameter scale, a single H200 (141~GB VRAM) is used. All measurements use bfloat16 precision for weights, activations, and the KV cache.

Measurements use the \texttt{vllm bench throughput} benchmark with the following configuration. Requests are pre-queued. Prefix caching is disabled. The maximum model length is set to the sum of the input length and the decode length for each configuration. Input tokens are sampled randomly. The maximum number of batched tokens is 32,768; for compressed models this budget is applied in terms of super-tokens, so a 2$\times$ compressed model with a budget of 32,768 super-tokens processes up to 65,536 input tokens per batch, equalizing activation memory and providing a fair comparison across compression levels. Output length is fixed regardless of model output. GPU memory utilization is set to 80\% on the A100 and 90\% on the H200.

The maximum number of sequences admitted in parallel is set to the exact maximum that fits into VRAM as reported by vLLM, with an absolute cap of 2048 sequences. This setting fully eliminates preemptions and produces clean throughput measurements. The cap of 2048 was validated as non-binding in this sense: at the smallest tested context length for the smallest model (79M), where the cap has the largest potential effect, raising it further produced no throughput gain, so 2048 was adopted for all configurations.

CUDA graph capture sizes cover the full range from 1 up to the maximum admitted sequence count, with step sizes that increase geometrically: steps of 1 for sizes 1, 2, 4; steps of 8 up to 256; steps of 16 from 256 to 512; steps of 32 from 512 to 1024; and steps of 64 from 1024 to 2048. This coverage maximizes decode throughput by minimizing padding in the captured graphs.

Prefill uses vLLM's default piecewise-compiled implementation. Decode uses full CUDA graph compilation. Continuous batching and chunked prefill are both enabled.

For each configuration, a single warmup pass over one sequence is performed before timing begins. Timing covers two full waves of either prefill or decode requests, where one wave corresponds to filling VRAM to the maximum admitted sequence count (or the 2048 cap). Using two waves ensures that measurements are not dominated by startup overhead.

Decode throughput results are reported only for context lengths at which the MHA $1\times$ baseline fits at least 4 sequences in parallel. Below this threshold, integer rounding in vLLM's batch size selection introduces systematic upward artifacts in measured throughput that affect all configurations equally but obscure the relative comparison.

Prefill speedup is reported relative to the GQA 8:1 baseline. Decode speedup is reported relative to the MHA $1\times$ baseline. Both baselines use randomly initialized weights. The throughput of a randomly initialized model is identical to that of a trained model of the same architecture; this is stated explicitly in all relevant figure captions.

The flash attention kernel selection in vLLM depends on the internal sequence length seen by the attention operation. Because compressed models present shorter internal sequences than uncompressed models of the same nominal context length, vLLM may select different split counts and tiling strategies for the two cases. This can produce systematic differences of up to approximately 30\% in kernel-level throughput that are unrelated to the architectural efficiency of the compression itself. This effect is visible in the decode throughput figures as residual spread between configurations with the same total KV compression factor; it does not affect the prefill results, where the dominant operation is the full quadratic attention over the compressed sequence.

\section{Theoretical FLOPs}
\label{app:theoretical_flops}

\paragraph{Architecture constants}
\begin{itemize}
  \item $n$: number of Transformer blocks (depth).
  \item $h$: hidden size.
  \item $d$: size of one attention head ($d=64$).
  \item $n_q$: number of query heads.
  \item $n_{kv}$: number of key/value heads ($n_{kv}=n_q$ for MHA, $n_{kv}<n_q$ for GQA; $n_q$ is divisible by $n_{kv}$).
  \item $u$: FFN up-projection dimension  
  \item $v$: vocabulary size ($v=128256$).
\end{itemize}

\paragraph{Variables}
\begin{itemize}
  \item $H$: number of tokens already in the history (KV cache).
  \item $T$: number of new tokens processed in this forward pass.
  \item $T_{\text{out}}\le T$: number of positions for which logits are computed
        ($T_{\text{out}}=T$ for training or full scoring, $T_{\text{out}}=1$ for inference prefill or decode).
\end{itemize}
Decode corresponds to $H>0,\,T=1$ and prefill to $H=0,\,T>1$.

\paragraph{Derived quantities}
\begin{itemize}
  \item $g = n_q + n_{kv}$.
  \item $P(H,T) = TH + \tfrac{T(T+1)}{2}$: number of unmasked causal query--key pairs
        (new token $i\in\{1,\dots,T\}$ attends to $H+i$ keys).
\end{itemize}

\paragraph{Conventions}
\begin{enumerate}
  \item A matrix product $(a\times b)\cdot(b\times c)$ costs $2abc$ FLOPs
        (one multiply and one add per multiply-accumulate).
  \item Every elementwise operation (add, multiply, divide, negate, compare, $\exp$, $\sqrt{\cdot}$, reciprocal) costs 1 FLOP.
  \item The embedding lookup (a gather) and the RoPE $\cos/\sin$ cache (computed once, only sliced afterwards) cost 0 FLOPs.
        Reshapes and KV-cache reads and writes also cost 0.
  \item The $H$ cached tokens are not recomputed; their keys already carry RoPE.
  \item Attention (FlashAttention~2) counts only unmasked causal pairs.
        The blockwise online-softmax rescaling and the log-sum-exp store are excluded.
        The softmax scale $1/\sqrt{d}$ costs 1 FLOP per pair.
  \item The Exact column counts all operations above, including scalar operations
        (the divide, the $\epsilon$ addition, the $\sqrt{\cdot}$ and the reciprocal in RMSNorm).
  \item The Matmul-only column keeps only matrix multiplications
        (Q/K/V and output projections, $QK^\top$ and $PV$, the SwiGLU projections, and the LM head).
        It sets RMSNorm, RoPE, SiLU and gating, softmax, and residual additions to zero.
\end{enumerate}

\subsection{Baseline}

\begin{table}[h]
\centering
\caption{Per-block forward FLOPs for $T$ new tokens after $H$ cached tokens.
Multiply each entry by $n$.}
\label{tab:flops-per-layer}
\small
\begin{tabular}{lll}
\toprule
Component & Exact & Matmul-only \\
\midrule
RMSNorm (attention) & $T(4h+3)$ & $0$ \\
Q/K/V projections & $2Thd\,(n_q+2n_{kv})$ & $2Thd\,(n_q+2n_{kv})$ \\
RoPE (Q and K) & $3.5\,T\,d\,g$ & $0$ \\
Attention core ($QK^\top$, softmax, $PV$, normalization) & $n_q\big[(4d+5)\,P + Td\big]$ & $4\,d\,n_q\,P$ \\
Output projection & $2T\,n_q\,d\,h$ & $2T\,n_q\,d\,h$ \\
Residual add (attention) & $Th$ & $0$ \\
RMSNorm (MLP) & $T(4h+3)$ & $0$ \\
SwiGLU up$_1$, up$_2$ & $4Thu$ & $4Thu$ \\
SiLU and gate product & $6Tu$ & $0$ \\
Down projection & $2Thu$ & $2Thu$ \\
Residual add (MLP) & $Th$ & $0$ \\
\bottomrule
\end{tabular}
\end{table}

\begin{table}[h]
\centering
\caption{Forward FLOPs incurred once per model (not multiplied by $n$).}
\label{tab:flops-per-model}
\small
\begin{tabular}{lll}
\toprule
Component & Exact & Matmul-only \\
\midrule
Embedding lookup & $0$ & $0$ \\
Final RMSNorm & $T_{\text{out}}(4h+3)$ & $0$ \\
LM head & $2\,T_{\text{out}}\,h\,v$ & $2\,T_{\text{out}}\,h\,v$ \\
\bottomrule
\end{tabular}
\end{table}

\paragraph{Matmul-only total}
Summing \cref{tab:flops-per-layer} (times $n$) and \cref{tab:flops-per-model}:
\begin{equation}
\mathrm{FLOPs}(H,T,T_{\text{out}})
= n\Big[\,T\big(4\,h\,d\,g + 6\,h\,u\big) + 4\,d\,n_q\,\big(TH + \tfrac{T(T+1)}{2}\big)\Big] 
+ 2\,T_{\text{out}}\,h\,v \text{\quad{}.}
\end{equation}

Training uses $H = 0$ and $T_{\text{out}} = T$, prefill uses $H = 0$ and $T_{\text{out}} = 1$, while decode uses $T = 1$ and $T_{\text{out}} = 1$, leading to special cases:

\begin{equation}
\mathrm{FLOPs}_{\text{train}}(T)
= n\Big[\,T\big(4\,h\,d\,g + 6\,h\,u\big) + 2\,d\,n_q\,T\,(T+1)\Big] 
+ 2\,T\,h\,v \text{\quad{},}
\end{equation}

\begin{equation}
\mathrm{FLOPs}_{\text{prefill}}(T)
= n\Big[\,T\big(4\,h\,d\,g + 6\,h\,u\big) + 2\,d\,n_q\,T\,(T+1)\Big] 
+ 2\,h\,v \text{\quad{}and}
\end{equation}

\begin{equation}
\mathrm{FLOPs}_{\text{decode}}(H)
= n\Big[\big(4\,h\,d\,g + 6\,h\,u\big) + 4\,d\,n_q\,(H + 1)\Big] 
+ 2\,h\,v \text{\quad{}.}
\end{equation}

\subsection{Compressed Model}

Compressed models use the compression factor $X$ and need different FLOPs depending on whether they are used in training, prefill or decode. 

We use $T_X = \frac{T}{X}$ and $H_X = \frac{H}{X}$ to express the compressed sequence length that is used in the trunk of the transformer.

\paragraph{Training}

In training, as per the training construction (\cref{sec:training_construction}), $X$ sequences with length $T_X$ are run in parallel, and the compressor is invoked once per sequence, $X$ times in total.

\begin{table}[h]
\centering
\caption{Additional forward FLOPs incurred once per compressed model (not multiplied by $n$). The post-embedding RMSNorm is merged into the embedding at inference.}
\label{tab:additional-flops-per-model}
\small
\begin{tabular}{lll}
\toprule
Component & Exact & Matmul-only \\
\midrule
\multicolumn{3}{c}{\textbf{Training}}\\
\midrule
Post-embedding RMSNorm & $T\,(4h+3)$ & $0$ \\
Linear compression Projection & $2\,X\,T\,h^2$ & $2\,X\,T\,h^2$ \\
Post-compression RMSNorm & $X\,T_X\,(4h+3)$ & $0$ \\
\midrule
\multicolumn{3}{c}{\textbf{Inference}}\\
\midrule
Post-embedding RMSNorm & $0$ & $0$ \\
Linear compression Projection & $2\,T\,h^2$ & $2\,T\,h^2$ \\
Post-compression RMSNorm & $T_X\,(4h+3)$ & $0$ \\
\bottomrule
\end{tabular}
\end{table}

All components of \cref{tab:flops-per-layer} now use $T_X$ instead of $T$ and $H_X$ instead of $H$, but are multiplied by $X\,n$ instead of just $n$. For training $T_{\text{out}} = T$ and $H = 0$. Additionally, FLOPs from the compressor (\cref{tab:additional-flops-per-model}) are added, leading to matmul-only total:
\begin{align}
\mathrm{FLOPs}_{\text{X,train}}(X,T)
&= X\,n\Big[\,T_X\big(4\,h\,d\,g + 6\,h\,u\big) + 4\,d\,n_q\,\tfrac{T_X(T_X+1)}{2}\Big] + 2\,T\,h\,v + 2\,X\,T\,h^2 \nonumber \\
&= n\Big[\,T\big(4\,h\,d\,g + 6\,h\,u\big) + \frac{2\,d\,n_q\,T\,(T+X)}{X}\Big] + 2\,T\,h\,v + 2\,X\,T\,h^2 \text{\qquad{}.}
\end{align}

\paragraph{Prefill}

Prefill does not require the $X$ parallel sequences that training needs and only requires a single compressor forward per block. We also assume $T_{\text{out}} = 1$ and $H = 0$. Therefore, the total works out to be:

\begin{align}
\mathrm{FLOPs}_{\text{X,prefill}}(X,T)
&= n\Big[\,T_X\big(4\,h\,d\,g + 6\,h\,u\big) + 4\,d\,n_q\,\tfrac{T_X(T_X+1)}{2}\Big] + 2\,h\,v + 2\,T\,h^2 \nonumber \\
&= n\Big[\,\frac{T}{X}\big(4\,h\,d\,g + 6\,h\,u\big) + \frac{2\,d\,n_q\,T\,(T+X)}{X^2}\Big] + 2\,h\,v + 2\,T\,h^2 \text{\qquad{}.}
\end{align}

\paragraph{Decode}

In decode, one full block is resubmitted at a time, leading to $T = X$ and $T_X = 1$. The history $H$ gets compressed to $H_X$ and $T_{\text{out}} = 1$.
Therefore, the total works out to be:

\begin{align}
\mathrm{FLOPs}_{\text{X,decode}}(X,H)
&= n\Big[\,T_X\big(4\,h\,d\,g + 6\,h\,u\big) + 4\,d\,n_q\,\big(T_XH_X + \tfrac{T_X(T_X+1)}{2}\big)\Big] + 2\,h\,v + 2\,X\,h^2 \nonumber \\
&= n\Big[\big(4\,h\,d\,g + 6\,h\,u\big) + \frac{4\,d\,n_q\,(H+X)}{X}\Big] + 2\,h\,v + 2\,X\,h^2 \text{\qquad{}.}
\end{align}

\section{Full Benchmark Results}
\label{app:full_benchmarks}

All benchmarks are evaluated with the EleutherAI LM Evaluation Harness \citep{eval-harness} in default settings. \cref{tab:benchmarks_79,tab:benchmarks_234} report the complete grids at 79M and 234M; the complete 537M grid appears as \cref{tab:benchmarks_537} in the main text. NIAH is reported as the average over all eight subtasks and the context lengths 1024, 2048, 4096, and 8192.

\paragraph{Benchmark descriptions.}
\begin{itemize}
    \item \textbf{Wiki}: Bits-per-byte (BPB) on Wikitext-103~\citep{wikitext}, lower is better.
    \item \textbf{Lmbd}: Accuracy on the Lambada OpenAI split~\citep{lambada}, higher is better.
    \item \textbf{HS}: Normalised accuracy on HellaSwag~\citep{hellaswag}, measured with \texttt{acc\_norm}, higher is better.
    \item \textbf{PIQA}: Normalised accuracy on the Physical Interaction: Question Answering benchmark~\citep{piqa}, measured with \texttt{acc\_norm}, higher is better.
    \item \textbf{ARC-E}: Normalised accuracy on the Easy split of the AI2 Reasoning Challenge~\citep{arc}, measured with \texttt{acc\_norm}, higher is better.
    \item \textbf{ObQA}: Normalised accuracy on OpenBookQA~\citep{openbookqa}, measured with \texttt{acc\_norm}, higher is better.
    \item \textbf{SciQ}: Normalised accuracy on SciQ~\citep{sciq}, measured with \texttt{acc\_norm}, higher is better.
    \item \textbf{NIAH}: Needle-in-a-Haystack (RULER) score~\citep{ruler}, averaged over all eight
    subtasks (\texttt{niah\_single\_1}, \texttt{niah\_single\_2}, \texttt{niah\_single\_3},
    \texttt{niah\_multikey\_1}, \texttt{niah\_multikey\_2}, \texttt{niah\_multikey\_3},
    \texttt{niah\_multiquery}, \texttt{niah\_multivalue}) and over context lengths
    1024, 2048, 4096, and 8192 tokens, higher is better.
\end{itemize}

\begin{table}[h]
\centering
\caption{Full benchmark results at 79M non-embedding parameters. NIAH is averaged over subtasks and context lengths (1024, 2048, 4096, 8192).}
\label{tab:benchmarks_79}
\small
\begin{tabular}{lcccccccc}
\toprule
Model & Wiki $\downarrow$ & Lmbd $\uparrow$ & HS $\uparrow$ & PIQA $\uparrow$ & ARC-E $\uparrow$ & ObQA $\uparrow$ & SciQ $\uparrow$ & NIAH $\uparrow$ \\
\midrule
MHA & 1.136 & 21.3\% & 27.0\% & 58.4\% & 36.5\% & 24.6\% & 54.5\% & 4.5\% \\
MHA $1\times$ & \textbf{1.108} & \textbf{22.7\%} & 27.4\% & \textbf{59.5\%} & 38.5\% & 27.2\% & 61.6\% & \textbf{17.7\%} \\
GQA2 $1\times$ & 1.115 & 20.1\% & \textbf{27.6\%} & 57.8\% & 36.6\% & 25.4\% & \textbf{62.6\%} & 9.4\% \\
GQA4 $1\times$ & 1.123 & 21.5\% & 26.9\% & 59.0\% & 38.4\% & 26.6\% & 58.3\% & 11.8\% \\
GQA8 $1\times$ & 1.137 & 18.1\% & 27.0\% & 58.3\% & 37.5\% & 25.4\% & 58.8\% & 14.5\% \\
MHA $2\times$ & 1.131 & 20.0\% & 26.9\% & 58.8\% & \textbf{38.9\%} & 25.0\% & 54.8\% & 9.7\% \\
GQA2 $2\times$ & 1.137 & 18.4\% & 26.2\% & 58.7\% & 36.9\% & 25.8\% & 54.0\% & 6.9\% \\
GQA4 $2\times$ & 1.148 & 18.0\% & 26.6\% & 59.0\% & 36.4\% & \textbf{27.6\%} & 54.9\% & 9.8\% \\
MHA $4\times$ & 1.168 & 15.3\% & 26.5\% & 58.8\% & 37.2\% & 25.8\% & 53.8\% & 1.8\% \\
GQA2 $4\times$ & 1.185 & 12.6\% & 26.6\% & 57.7\% & 36.7\% & 25.0\% & 53.0\% & 2.0\% \\
MHA $8\times$ & 1.308 & 2.1\% & 25.8\% & 57.2\% & 33.6\% & 25.2\% & 42.3\% & 0.0\% \\
\bottomrule
\end{tabular}
\end{table}

\begin{table}[h]
\centering
\caption{Full benchmark results at 234M non-embedding parameters. NIAH is averaged over subtasks and context lengths (1024, 2048, 4096, 8192).}
\label{tab:benchmarks_234}
\small
\begin{tabular}{lcccccccc}
\toprule
Model & Wiki $\downarrow$ & Lmbd $\uparrow$ & HS $\uparrow$ & PIQA $\uparrow$ & ARC-E $\uparrow$ & ObQA $\uparrow$ & SciQ $\uparrow$ & NIAH $\uparrow$ \\
\midrule
MHA & 0.971 & 29.9\% & 31.1\% & 62.2\% & 41.9\% & \textbf{29.2\%} & 67.5\% & 26.0\% \\
MHA $1\times$ & \textbf{0.946} & \textbf{32.7\%} & \textbf{32.3\%} & 63.7\% & \textbf{44.0\%} & 26.2\% & \textbf{70.2\%} & \textbf{40.0\%} \\
GQA2 $1\times$ & 0.960 & 31.0\% & 32.0\% & 64.0\% & 43.1\% & \textbf{29.2\%} & 68.7\% & 36.5\% \\
GQA4 $1\times$ & 0.956 & 31.9\% & 31.8\% & 63.6\% & 43.4\% & 28.6\% & 67.4\% & 34.6\% \\
GQA8 $1\times$ & 0.965 & 29.4\% & 31.1\% & \textbf{64.6\%} & 42.4\% & 29.0\% & 68.0\% & 36.9\% \\
MHA $2\times$ & 0.960 & 32.0\% & 32.1\% & 63.5\% & 42.4\% & 28.4\% & 67.2\% & 39.7\% \\
GQA2 $2\times$ & 0.964 & 30.5\% & 32.2\% & 64.1\% & 41.7\% & 28.2\% & 65.5\% & 32.7\% \\
GQA4 $2\times$ & 0.974 & 30.5\% & 31.5\% & 64.2\% & 42.6\% & 27.6\% & 65.6\% & 32.5\% \\
MHA $4\times$ & 0.996 & 27.1\% & 31.3\% & 63.8\% & 43.1\% & 28.4\% & 63.8\% & 31.5\% \\
GQA2 $4\times$ & 0.995 & 27.1\% & 30.3\% & 62.2\% & 42.1\% & 25.2\% & 61.6\% & 26.9\% \\
MHA $8\times$ & 1.030 & 18.8\% & 29.8\% & 61.8\% & 41.5\% & 26.2\% & 57.1\% & 15.2\% \\
\bottomrule
\end{tabular}
\end{table}

\section{Per-Subtask NIAH Results}
\label{app:niah_subtasks}

\cref{tab:niah_subtasks} reports per-subtask NIAH accuracy at the four headline context lengths for the MHA $1\times$ baseline and the $2\times$ compressed model at 537M. The aggregate NIAH numbers in the main text and in the tables above are unweighted means over these eight subtasks and four lengths; the per-length averages in the bottom row reproduce the aggregate values. Degradation concentrates on \texttt{niah\_single\_3}, while \texttt{niah\_multivalue} is the subtask where the compressed model loses least, even outperforming the baseline at some compression ratios and sequence lengths. At 8192 tokens, the residual gap on \texttt{niah\_single\_2} is small (56.2\% vs.\ 57.0\%), and the degradation with increasing context length is smooth for all models. The \texttt{multikey\_2} and \texttt{multikey\_3} subtasks sit near zero for all models at all lengths, including the uncompressed baseline, diluting, but not distorting, the task average for cross-model comparisons.

\begin{table}[h]
\centering
\caption{Per-subtask NIAH accuracy (\%) at 537M for the MHA $1\times$ baseline and the MHA $2\times$ compressed model, at the four evaluated context lengths. The bottom row is the unweighted average over the eight subtasks at each length, which reproduces the aggregate NIAH values reported in the main text.}
\label{tab:niah_subtasks}
\small
\begin{tabular}{l cccc cccc}
\toprule
 & \multicolumn{4}{c}{MHA $1\times$} & \multicolumn{4}{c}{MHA $2\times$} \\
\cmidrule(lr){2-5} \cmidrule(lr){6-9}
Subtask & 1024 & 2048 & 4096 & 8192 & 1024 & 2048 & 4096 & 8192 \\
\midrule
\texttt{single\_1}   & 100.0 & 100.0 & 100.0 & 92.6 & 100.0 & 99.8 & 100.0 & 99.2 \\
\texttt{single\_2}   & 100.0 & 100.0 & 99.2  & 57.0 & 100.0 & 99.4 & 92.2  & 56.2 \\
\texttt{single\_3}   & 96.2  & 93.0  & 95.0  & 80.0 & 83.0  & 82.8 & 77.6  & 55.8 \\
\texttt{multikey\_1} & 47.6  & 45.0  & 37.8  & 47.0 & 56.2  & 49.6 & 45.6  & 39.2 \\
\texttt{multikey\_2} & 1.4   & 1.6   & 0.6   & 0.0  & 6.2   & 3.6  & 2.8   & 0.8  \\
\texttt{multikey\_3} & 6.4   & 2.0   & 0.0   & 0.0  & 2.8   & 1.2  & 0.2   & 0.0  \\
\texttt{multiquery}  & 21.5  & 20.7  & 19.0  & 22.6 & 25.6  & 24.1 & 24.9  & 22.6 \\
\texttt{multivalue}  & 15.5  & 13.8  & 14.2  & 17.0 & 28.4  & 22.9 & 26.7  & 22.1 \\
\midrule
Average              & 48.6  & 47.0  & 45.7  & 39.5 & 50.3  & 47.9 & 46.3  & 37.0 \\
\bottomrule
\end{tabular}
\end{table}

\end{document}